\documentclass[conference]{IEEEtran}
\IEEEoverridecommandlockouts

\usepackage{cite}
\usepackage{amsmath,amssymb,amsfonts}
\usepackage{algorithmic}  
\usepackage{algorithm} 

\usepackage{array}

\usepackage{graphicx}
\usepackage{textcomp}
\usepackage{xcolor}
\usepackage{xspace}
\usepackage{url}
\usepackage{booktabs}

\usepackage{tabularx}

\usepackage{caption}
\usepackage{subcaption}

\usepackage[show]{chato-notes}

\def\BibTeX{{\rm B\kern-.05em{\sc i\kern-.025em b}\kern-.08em
    T\kern-.1667em\lower.7ex\hbox{E}\kern-.125emX}}

\newcommand{\myalg}{CoMask\xspace}
\newcommand{\har}{HARBox\xspace}
\newcommand{\cif}{CIFAR-10\xspace}
\newcommand{\fem}{FEMNIST\xspace}
\newcommand{\fed}{FedAvg\xspace}
\newcommand{\scaf}{SCAFFOLD\xspace}
\newcommand{\her}{Hermes\xspace}
\newcommand{\niid}{non-IID\xspace}
\newcommand{\pac}{PACFL\xspace}
    
\begin{document}

\title{\myalg{}: Collaborative Masking in Cluster-based Decentralized Learning\thanks{Accepted at IEEE ICPADS 2026. \copyright~2026 IEEE. Personal use of this
material is permitted. Permission from IEEE must be obtained for all other
uses, in any current or future media, including reprinting/republishing this
material for advertising or promotional purposes, creating new collective
works, for resale or redistribution to servers or lists, or reuse of any
copyrighted component of this work in other works. This work has been funded by the NOUS project (A catalyst for EuropeaN ClOUd Services in the era of data spaces, high-performance and edge computing) HORIZON-CL4-2023-DATA-01-02 project, G.A. n. 101135927. \\ We acknowledge ISCRA for awarding this project access to the LEONARDO supercomputer, owned by the EuroHPC Joint Undertaking, hosted by CINECA (Italy) .}
}

\author{
\IEEEauthorblockN{Saul Urso\IEEEauthorrefmark{1}\IEEEauthorrefmark{3},
Emanuele Carlini\IEEEauthorrefmark{1},
Patrizio Dazzi\IEEEauthorrefmark{1}\IEEEauthorrefmark{3},
Matteo Mordacchini\IEEEauthorrefmark{2},
}
\IEEEauthorblockA{\IEEEauthorrefmark{1}\textit{Institute of Information Science and Technologies, National Research Council (CNR), Italy}}
\IEEEauthorblockA{\IEEEauthorrefmark{2}\textit{Institute of Informatics and Telematics, National Research Council (CNR), Italy}}
\IEEEauthorblockA{\IEEEauthorrefmark{3}\textit{University of Pisa, Department of Computer Science, Italy}}
\IEEEauthorblockA{
saul.urso@phd.unipi.it, emanuele.carlini@isti.cnr.it, patrizio.dazzi@unipi.it, matteo.mordacchini@iit.cnr.it}}

\maketitle

\begin{abstract}

Two fundamental challenges in Federated Learning (FL) are handling non-IID data and reducing communication overhead.
To address these, we introduce \textbf{\myalg{}} (Collaborative Masking), a decentralized FL framework that combines autonomous client clustering with collaborative cluster-level model pruning.
Clients self-organize into clusters based on the semantic dissimilarity of local data embeddings and elect a cluster leader via decentralized protocols.
Within clusters, \myalg collaboratively constructs a pruning mask to derive a unified, communication-efficient cluster model, significantly reducing the size of transmitted model updates.
%
%
%
Extensive experiments on \har{}, \fem{}, and \cif{} show that \myalg{} improves the accuracy–communication trade-off across heterogeneous settings. In its default configuration, \myalg{} reduces communication costs substantially with limited accuracy degradation, and in some settings it also improves global accuracy over standard baselines. The benefits are particularly evident when client data exhibit meaningful semantic clusters, highlighting the potential of cluster-level collaborative masking for resource-constrained decentralized learning.
%
\end{abstract}

\begin{IEEEkeywords}
decentralized learning, personalized federated learning, communication efficiency
\end{IEEEkeywords}

\section{Introduction}
\label{sec:introduction}

Federated Learning (FL)~\cite{mcmahanFedAvg,liuRecentAdvances2024} enables clients to collaboratively train models~\cite{bonawitzScale2019} without sharing raw data. 
However, large-scale edge deployments remain constrained by two main issues: statistical heterogeneity~\cite{gNonIIDDataFederated2024} and communication overhead~\cite{kairouz2021advances}, especially with large models~\cite{HeResnet2016}. Non-IID data can bias global aggregation and slow convergence, while repeated exchanges of model updates make training expensive in bandwidth-constrained and unreliable networks.
In this work, we argue that addressing these two challenges requires going beyond individual client personalization.
In particular, it requires fostering collaboration among semantically similar client groups.
%
%
To address these issues, we propose Collaborative Masking (\myalg), a decentralized federated learning framework where clients autonomously cluster and jointly compute a shared pruning mask per cluster. Clustering and mask derivation operate in a distributed manner, removing central bottlenecks and enabling scalability in large, heterogeneous environments.
Cluster leaders act as lightweight coordinators within their clusters, not as global aggregators.
%
%
%
%
To address the challenges posed by non-IID data, \myalg draws on concepts from Personalized Federated Learning (PFL)~\cite{tanPersonalizedFederatedLearning2023}.
Specifically, it groups clients into disjoint clusters based on the dissimilarity of their local datasets~\cite{vahidian2023efficient}.
In contrast to fully personalized schemes that maintain a single sparse model per client, \myalg focuses on an intermediate level of personalization at the cluster level.
Training is then carried out independently within each cluster, allowing specialization to the distinct data characteristics of its clients.
A key element of \myalg is the \textit{collaborative, distributed mechanism to construct a pruning mask} specific to each cluster.
Clients repeatedly derive and exchange local masks within the cluster until they converge on a unified, aggregated cluster-level mask.
This common masking technique prunes parameters deemed low-utility, thereby compressing the model with minimal accuracy degradation.
As a result, \myalg significantly lowers communication costs while preserving model performance.
Pruning inherently entails a cost–performance trade-off, which we analyze in depth, while simultaneously mitigating non-IID effects by strengthening local personalization~\cite{li_hermes_2021}.
%
A preliminary version of this work derived an analytical model of \myalg's communication cost~\cite{11623160}; in this paper, we provide a complete description of the system and comprehensively evaluate its behavior across different clustering, pruning, and mask-consolidation settings.
\myalg{} targets decentralized deployments in which clients can exchange compact metadata during an initial organization phase and then train independently within clusters. The initial clustering phase assumes peer-to-peer exchange of compact dataset embeddings, whereas subsequent learning and mask consolidation are coordinated only by cluster-local leaders. Thus, \myalg{} avoids a global aggregation server, while relying on lightweight cluster-level coordination.
%
This direction is aligned with recent views of networked intelligence in which decentralized agents and edge/federated learning mechanisms support scalable and resilient intelligent ecosystems~\cite{dazzi2025internet}.
We evaluate CoMask through large-scale simulations on three benchmark datasets and models, focusing on accuracy, communication overhead, and their trade-offs across pruning, mask consolidation, and clustering settings.
%
The results demonstrate that only a small subset of client masks is sufficient to construct an effective cluster-level mask. 
Overall, \myalg{} demonstrates that collaborative, cluster-level pruning can substantially reduce communication overhead while maintaining competitive accuracy, particularly when client data are highly clusterable, allowing a few shared masks to capture most of the salient structure.

\section{Related Work}
\label{sec:related-work}

The standard framework for Federated Learning (FL), \fed \cite{mcmahanFedAvg}, provides a robust baseline for IID data settings. However, to mitigate the client drift inherent in non-IID environments, foundational modifications such as \scaf \cite{karimireddySCAFFOLD2020} have been introduced to correct gradient bias via control variates. While these centralized methods establish the basis for global model aggregation, current research focuses on more specialized paradigms: clustering, model pruning, and decentralization.

\paragraph{Clustered Federated Learning}
Clustered FL mitigates statistical heterogeneity by grouping clients with similar data distributions. IFCA \cite{ghoshEfficient2020} assigns clients to cluster-specific models according to local empirical loss, while ClusterFL \cite{ouyang2021clusterfl} clusters clients from similarities among model updates and PACFL \cite{vahidian2023efficient} uses data embeddings before training. More recent approaches combine clustering with model compression: PRISAM \cite{changPRISAM2025} clusters clients using BatchNorm statistics before pruning, while FedConv \cite{shenFedconv2025} jointly addresses statistical heterogeneity and model efficiency.

\paragraph{Pruning-based Federated Learning}
Model pruning \cite{chengSurvey2024} reduces computation, memory, and communication costs by removing redundant model components. In FL, pruning has also been used to construct client-specific models: Hermes \cite{li_hermes_2021} learns personalized models through structured pruning, LotteryFL \cite{li2021LotteryFL} adopts unstructured pruning based on the Lottery Ticket Hypothesis, and TailorFL \cite{dengTailorFL2023} shares pruning masks among clients with similar pruning patterns. Recent work has explored other uses of pruning, including initialization-time pruning in FedTiny \cite{huangTiny2023} and robustness to poisoning attacks in FedLTH \cite{zhangFedLTH2025}.

\paragraph{Decentralized Federated Learning}
Decentralized Federated Learning (DFL) removes the central orchestrator and coordinates training directly among clients through peer-to-peer communication \cite{martinez2023Decentralized}. Methods such as DFedAvgM \cite{sun2023Decentralized} extend model aggregation to decentralized settings while providing convergence guarantees. Other approaches focus on reducing the communication cost of peer-to-peer training: GossipFL \cite{tang2022gossipfl} sparsifies the exchanged updates, while DisPFL \cite{dai2022DisPFL} combines decentralized learning with personalized sparse masks. More recently, DA-DPFL \cite{longDecentralized2025} further explores sparse personalized training in decentralized environments.

\paragraph{\myalg positioning}
\myalg lies at the intersection of decentralized learning, clustered architectures, and pruning-based personalization. Unlike traditional clustered FL, which requires centralized client-to-cluster assignment, \myalg enables autonomous self-organization via decentralized protocols and semantic embeddings. Whereas pruning methods like \her and LotteryFL produce personalized models per client, \myalg introduces mask consolidation to exploit intra-cluster similarity and form unified, communication-efficient cluster models. Unlike standard DFL, which relies on gossip, \myalg uses internal leader election to orchestrate learning within each cluster.

\section{Collaborative Masking}
\label{sec:methodology}

\begin{figure*}
    \centering
    \includegraphics[width=0.9\linewidth]{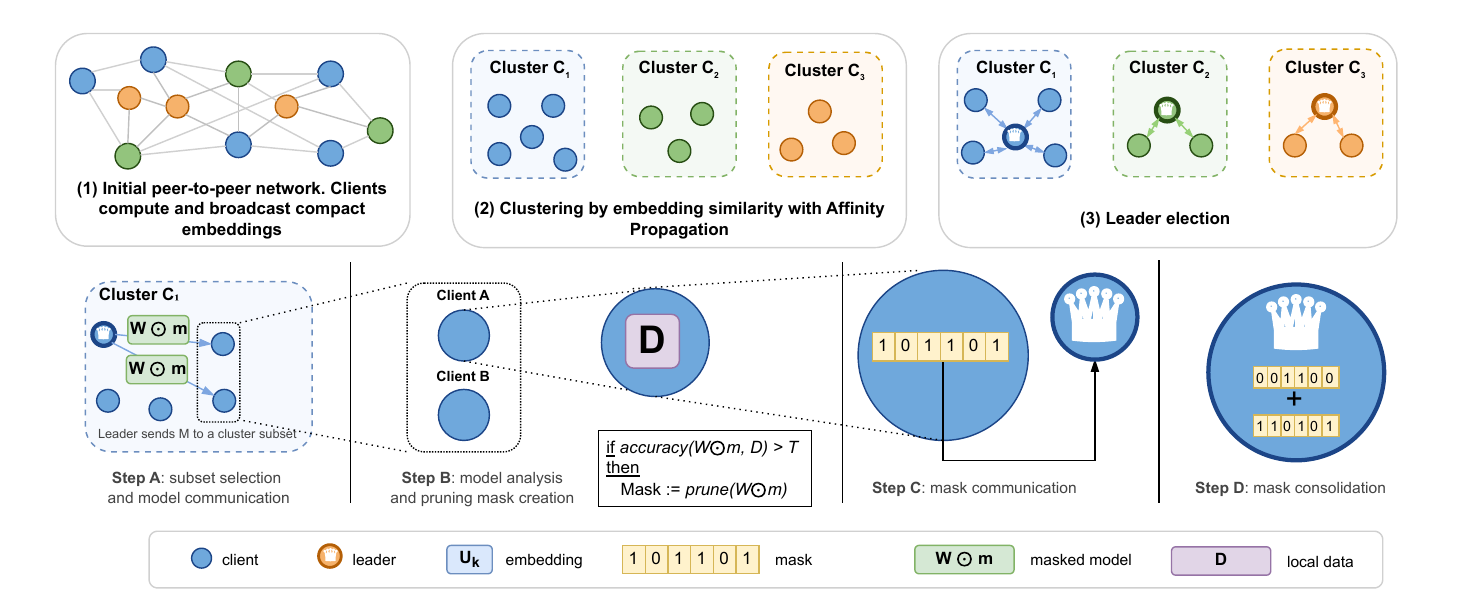}
     \caption{\myalg workflow. Clients exchange compact dataset embeddings, form semantic clusters, and elect a leader. Within each cluster, the leader sends the masked model to sampled clients, receives mask-votes from clients satisfying the accuracy threshold, and consolidates them into a cluster-level pruning mask.}
    \label{fig:system-overview}
\end{figure*}


\myalg (\textit{COllaborative MASKing}) is a decentralized PFL framework that allows clients to collaborate on pruning masks for federated learning models. It operates in a clustered client setting to reduce the impact on \niid data. Within each cluster, a cluster \textit{leader} coordinates model training and the creation of the pruning mask. \figurename{} \ref{fig:system-overview} illustrates a comprehensive overview of the \myalg system.
The mask is generated in two stages: first, clients propose their individual masks to the leader; second, the leader aggregates the mask-votes and distributes the pruned model to all clients within the cluster in future FL rounds. 
We assume that the pruning ratio, expressed as a percentage (e.g., 30\%), is a configurable system parameter followed by each leader. 
This design enables the system administrator to control the extent of pruning and, consequently, influence the reduction in communication costs. It is essential to note that pruning is not directly proportional to communication cost savings; these relationships are examined empirically in the following section (Section \ref{sec:results}).
Two key design aspects characterize \myalg:

\begin{itemize}
    \item \textbf{Performance-based mask selection}. Clients propose their local mask to the cluster only if the pruned model (i.e., the model with the mask applied) achieves performance above a predefined threshold. This ensures that only high-quality masks contribute to the cluster-level mask.
    \item \textbf{Gradual pruning}. Model pruning occurs in multiple stages, each removing a fraction of the target pruning ratio. For example, if the desired pruning ratio is 30\% and three stages are used, the model is pruned by 10\% at each stage. This design choice stems from empirical observations that aggressive pruning often prevents performance recovery. Gradual pruning enables the model to reconfigure after each step, improving convergence and overall performance.
\end{itemize}



\begin{algorithm}[tbp]
\caption{Decentralized Clustering and Leader Election}\label{alg:clustering}
\begin{algorithmic}[1]

\FOR{each client $k \in \{1, \dots, K\}$ \textbf{in parallel}} \label{line:clust-start-camep}
    \STATE $U_q^k \gets \mathrm{Embed}(D_k)$ \label{line:embed}
    \STATE Broadcast $U_q^k$ to all other clients $j \neq k$ \label{line:broadcast}
    \STATE $\mathbf{A}_{k} \gets \left[ \phi_{1}(U_q^k, U_q^j) \right]_{j=1}^K$ \label{line:all-dist}
\ENDFOR \label{line_clust-end-CAMEO}

\STATE $\{C_1, \dots, C_Z\} \gets \mathrm{DecentralizedClustering}(\mathbf{A})$ \label{line:clust}

\FOR{each cluster $C_z, z \in \{1, \dots, Z\}$}
    \STATE Elect leader $L_z$ for cluster $C_z$ \label{line:leader-elect}
\ENDFOR

\end{algorithmic}
\end{algorithm}


\subsection{Model Masking}

\begin{figure}
    \centering
    \includegraphics[width=0.8\linewidth]{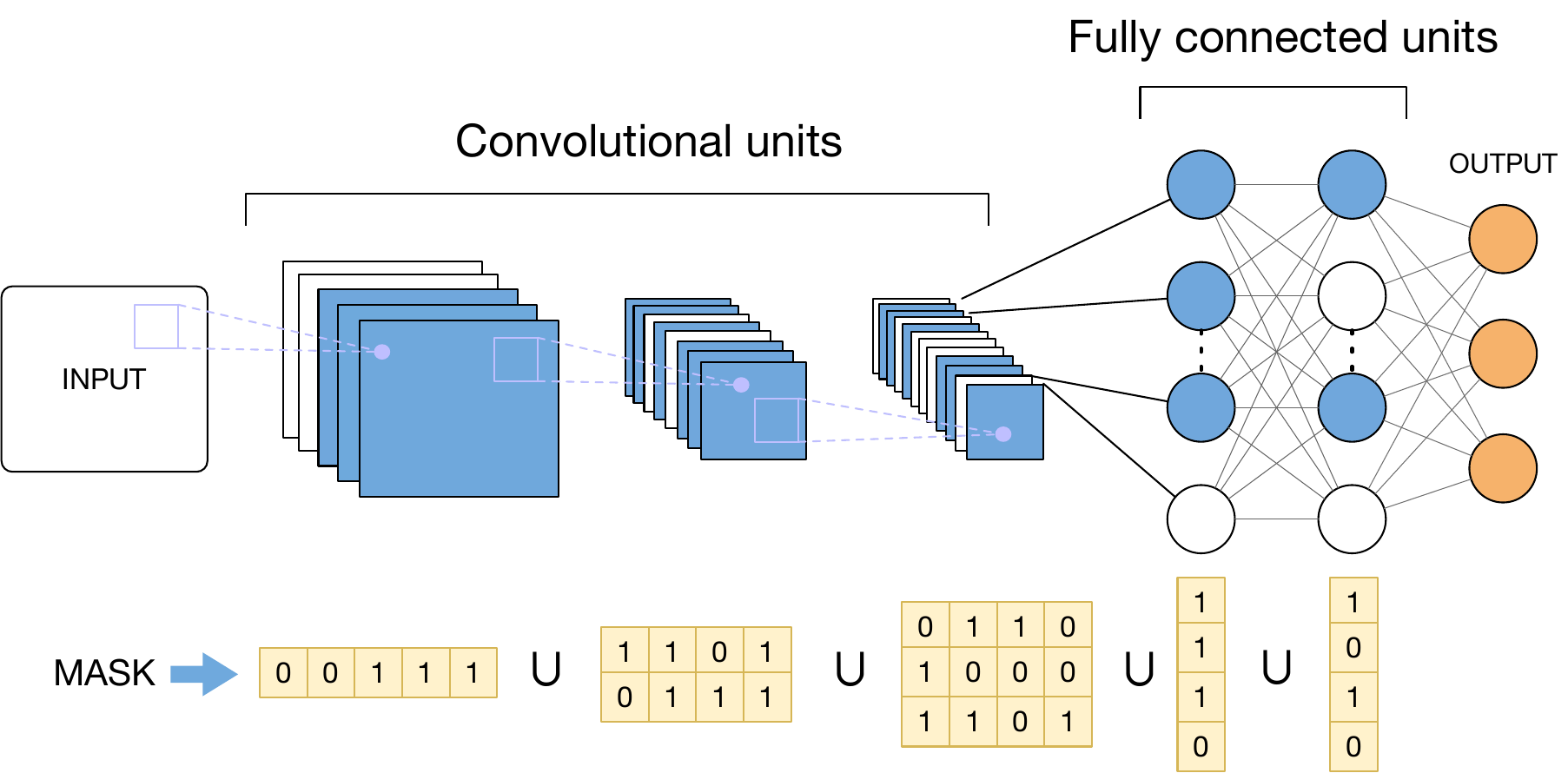}
    \caption{Example of a pruning mask in a CNN. For each learning unit, a bit indicates whether it is masked or not}
    \label{fig:mask}
\end{figure}

Model pruning~\cite{chengSurvey2024} reduces model size by removing redundant components, lowering both computation and communication costs. While \myalg{} can support different pruning strategies, we focus on structured pruning, which removes entire model units rather than individual parameters.
Structured pruning has two main advantages: it can provide training and inference speedups on standard hardware, and it requires much smaller pruning masks than unstructured approaches. For CNNs~\cite{liuRecentAdvances2024}, we define units as neurons in fully connected layers and filters in convolutional layers.
The mask is represented as a binary vector with one entry per unit (see Figure \ref{fig:mask}), indicating whether the unit is retained ($1$) or discarded ($0$). This representation is compact: for ResNet-18, our structured mask is approximately 1 KB, compared with about 1.3 MB for an unstructured mask.

\subsection{Clustering}

\myalg{} clusters clients with similar data distributions to mitigate \niid{} effects and support personalized mask construction. Algorithm~\ref{alg:clustering} summarizes the procedure.
We assume $K$ clients, each holding a local dataset $D_k = \{(x_{i,k}, y_{i,k})\}_{i=1}^{n_k}$ of $n_k$ samples, and connected through an all-to-all topology used only for the initial exchange of compact embeddings~\cite{10.1145/3730587}.

Each client computes a low-dimensional embedding $\mathbf{U}_{q}^{k}$ of its local data using truncated SVD~\cite{vahidian2023efficient} (line \ref{line:embed}).
Essentially, we are extracting the top $q$ most significant left singular vectors from each local dataset, which we denote as:
%
$\mathbf{U}_{q}^{k} = \left[\mathbf{u}_{1}, \mathbf{u}_{2}, \ldots, \mathbf{u}_{q}\right]$
with $q \ll \operatorname{rank}(D_k)$. This ensures that the embedding is small.

Clients exchange these embeddings and compute pairwise semantic dissimilarities using the smallest principal angle (lines \ref{line:broadcast}-\ref{line:all-dist}). This builds a dissimilarity matrix $\mathbf{A}$, whose entries represent the smallest principal angle between the subspaces spanned by the singular vectors of two clients, expressed as:
\begin{align}
    \mathbf{A}_{i, j} =  & \phi_{1}\left(\mathbf{U}_{q}^{i}, \mathbf{U}_{q}^{j}\right), \quad i, j = 1, \ldots, K. \label{eq:pacfl-matr}
\end{align}
Lower values indicate more similar data distributions. Each client stores its own row of the distributed dissimilarity matrix.

Clients then run decentralized clustering on these pairwise distances (line \ref{line:clust}). We use the decentralized version of Affinity Propagation~\cite{frey_clustering_2007}, obtaining non-overlapping groups of clients with similar data distributions. Finally, each cluster elects a local leader~\cite{ongaro2014raft} responsible for client sampling, aggregation, and mask consolidation (line \ref{line:leader-elect}). It is worth noting that \myalg is agnostic about the specific election mechanisms, as long as the election is decentralized.

%

\begin{algorithm}[htbp]
\caption{Intra-Cluster Federated Learning with Mask Consolidation}\label{alg:cameo}
\begin{algorithmic}[1]

\STATE \textbf{Initialize:} Cluster model $W^{(0)}_z$, cluster-level mask $m^{(0)}_z$, consolidation counter $c \gets 0$, and mask repository $\mathcal{V} \gets [\ ]$
    
\FOR{each round $t = 0, 1, \dots, T-1$}
    \STATE $\mathcal{S}_t \leftarrow$ Leader samples a subset of clients from cluster $C_z$ uniformly at random \label{line:sample}
    
    \FOR{each client $k \in \mathcal{S}_t$ \textbf{in parallel}}
        \STATE Client receives masked cluster model $W^{(t)}_{z} \odot m^{(t)}_{z}$ \label{line:cameo-get-weights}
        \STATE $W^{(t+1)}_{k}, m_k^{(t+1)} \gets \mathrm{ClientUpdate}(k; W^{(t)}_{z} \odot m^{(t)}_{z}, c < \mathrm{count})$ \label{line:cameo-client-update}
\IF{$m_k^{(t+1)}$ is returned}
    \STATE Append $m_k^{(t+1)}$ to $\mathcal{V}$ \label{line:store-mask}
\ENDIF
    \ENDFOR

    \STATE $W^{(t+1)}_{z} \gets \frac{\sum_{k \in \mathcal{S}_t} |D_k| W^{(t+1)}_{k}}{\sum_{k \in \mathcal{S}_t} |D_k|}$ \label{line:cameo-aggregation}
    \IF{$|\mathcal{V}| \geq p \cdot |C_z|$ \textbf{and} $c < \mathrm{count}$} \label{line:if-p}
        \STATE $m^{(t+1)}_{z} \gets \mathrm{ConsolidateMasks}(\mathcal{V}, r_p)$ \label{line:mask-uni}
        \STATE $c \gets c + 1$
        \STATE $\mathcal{V} \gets [\ ]$
    \ELSE
        \STATE $m^{(t+1)}_{z} \gets m^{(t)}_{z}$
    \ENDIF \label{line:end-if-p}
\ENDFOR

\end{algorithmic}
\end{algorithm}

\subsection{Leader operations}

After clustering, each cluster runs federated learning independently under the coordination of its leader. Algorithm~\ref{alg:cameo} summarizes the intra-cluster training loop.
We assume that the time is divided into $T$ discrete rounds.

At each round $t$, the leader samples a subset $S_t$ of clients (line \ref{line:sample}). The size of $S_t$ depends on the specific learning task and dataset. For instance, in our experiments, we used values ranging from 10\% down to 1\% of all available clients.
Then, the leader sends the selected clients the current model $W^{(t)}$ and mask $m^{(t)}$ (line \ref{line:cameo-get-weights}). Each client trains the model locally and responds with an updated model and, if the validation threshold on local data, a mask (line \ref{line:cameo-client-update} (see Section \ref{sec:client_update}).
Once the leader collects the models from the subset of clients, it generates a new model by averaging the models (line \ref{line:cameo-aggregation}).

If valid masks are received from at least $p\%$ of the cluster clients, the leader consolidates them into a new cluster-level mask $m^{(t+1)}$ (line \ref{line:mask-uni}). For each model unit, it counts how often the unit is retained across masks and prunes the least frequent units according to the pruning ratio $r_p$. The resulting mask (referred to as the \textit{cluster-level mask}) is then applied to the cluster model.

\begin{algorithm}[btp]
\caption{Client operations}\label{alg:client-update}
\textbf{Initialize:} Initialize the client model with $W^0$ \label{line:cameo-initi-weight}

\textbf{onUpdate}$(k; W, \mathit{pruning\_enabled})$:
\begin{algorithmic}[1]
    \STATE $acc \leftarrow$ evaluate $W$ on the local validation data $D_k^{val}$
    \IF{$acc > acc_{\text{threshold}}$ \AND\ $\mathit{pruning\_enabled}$} \label{line:if-client}
        \STATE $m_k^{(t+1)} \gets$ prune $W$ with the fixed pruning rate $r_p$ \label{line:mask-vote}
    \ENDIF
    \STATE $\widetilde{W} \leftarrow W$
    \STATE $\mathcal{B} \gets$ split local data $D_k^{\text{train}}$ into batches \label{line:local-train-start}
    \FOR{local epoch $i = 1$ to $E$}
        \FOR{each batch $b \in \mathcal{B}$}
            \STATE $\widetilde{W} \leftarrow \widetilde{W} - \eta \nabla \ell(\widetilde{W}, b)$ \COMMENT{$\eta$ Learning rate}
        \ENDFOR
    \ENDFOR \label{line:local-train-end}
    \STATE \RETURN $\widetilde{W}$ and $m_k^{(t+1)}$ (if created) to the leader \label{line:return-update}
\end{algorithmic}
\end{algorithm}

\subsection{Client operations}
\label{sec:client_update}

After the cluster leader selects a client for a round of FL, it sends the current cluster model to the client, which then checks two conditions (line \ref{line:if-client} of Algorithm \ref{alg:client-update}):
\textit{(i)}~whether the local validation accuracy exceeds the hyperparameter threshold ($0.1$–$0.5$, dataset-dependent; $acc > acc_{\text{threshold}}$);
(ii) whether pruning is enabled for the current round.
Assuming both conditions are verified, the client creates the mask-vote, which the leader uses to conduct mask consolidation.
When a client prunes, the resulting mask is not immediately applied to local training (lines \ref{line:local-train-start}-\ref{line:local-train-end}), but is sent to the cluster leader.
To generate the mask-vote, the client conducts structured pruning \cite{chengSurvey2024} with a fixed pruning rate $r_p$, ensuring at least $r_p\%$ units of the model are removed in the produced mask. 
The client then proceeds to conduct local training using the model received from the leader (lines \ref{line:local-train-start}-\ref{line:local-train-end}), minimizing the following loss function:
$\ell(W) = \ell_{D}(W) + \lambda R(W)$,
where \( \ell_{D}(W) \) represents the classification loss computed on the local dataset (we use the cross-entropy loss in our experiments) and  $R(W)$ is a sparsity inducing term, regulated by a regularization coefficient \( \lambda \) whose purpose is to balance the influence of the sparsity-inducing term on the learning process. 
Thus, in our case, we define the sparsity inducing terms $R(W)$ as follows:
\begin{equation}
\begin{aligned}
    R(W) & = R_{\text{conv}}(W) + R_{\text{fc}}(W), \\
R_{\text{conv}}(W) & = \sum_{l=1}^{W_{\text{conv}}} \left( \sum_{f_l=1}^{F_l} \left\| W_{f_l,:,:,:}^{(l)} \right\|_g \right), \\
R_{\text{fc}}(W) & = \sum_{l=1}^{W_{\text{fc}}} \left( \sum_{{\text{row}}_l=1}^{{\text{Row}}_l} \left\| W_{{\text{row}}_l,:}^{(l)} \right\|_g \right),
\end{aligned}\label{eq:prune-cameo}
\end{equation}
where \( \| \cdot \|_g \) denotes the group Lasso norm, defined as 
\[
\left\| W^{(g)} \right\|_g = \sqrt{ \sum_{i=1}^{\left| W^{(g)} \right|} \left( W_i^{(g)} \right)^2 },
\]
where \( F_l \) is the number of filters in the \( l \)-th convolutional layer, and \( {\text{Row}}_l \) is the number of rows in the \( l \)-th fully connected layer. \( \left| W^{(g)} \right| \) denotes the number of parameters in group \( W^{(g)} \).

Our regularizer is adapted from Hermes~\cite{li_hermes_2021}, but with fundamental distinctions. Unlike Hermes, which regularizes both filters and channels, we consider only filters (and rows in fully connected layers). This choice yielded better accuracy in the reference pruning implementation~\cite{wen2016learning}\footnote{\label{note:note1}\url{https://github.com/ZJCV/SSL}} and provides tighter control over the target pruning ratio, since jointly pruning filters and channels can substantially reduce the effective sparsity.

\section{Experimental setup}
\label{sec:exp-setup}


\begin{table*}[thb]
    \centering
    \caption{Summary and statistics of the training split of the datasets employed in the study.}
    \label{tab:datasets}
    \begin{tabular}{c|c|c|c|c|c|c|c}
        \textit{Name} & \textit{\# of classes} &\textit{ \# of samples} & \textit{\# of clients} & \textit{Samples per client} & \textit{Hopkins Statistic} \cite{HaigStatistical1996} & \textit{HD} \cite{gutierrezFedArtML2024} & \textit{Model}\\
        \midrule
        \cif{} Dir(0.1) & $10$ & $50,000$  & $100$   & $500.00 \pm 461.7$ & $0.62$ & $0.844 \pm 0.177$ & ResNet-18 \\
        \cif{} Dir(0.5) & $10$ & $50,000$  & $100$   & $500.00 \pm 157.87$ & $0.62$ & $0.635 \pm 0.141$ & ResNet-18 \\
        \fem{}          & $62$ & $543,646$ & $3,000$ & $181.22 \pm 71.00$  & $0.80$ & $0.392 \pm 0.103$ & MobileNet \\
        \har{}          & $5$  & $27,251$  & $120$   & $227.09 \pm 120.67$ & $0.97$ & $0.096 \pm 0.118$ & CNN
    \end{tabular}
\end{table*}

The primary objective of this experimental analysis is to assess whether \myalg can significantly reduce communication costs while preserving competitive accuracy under non-IID data distributions. To foster reproducibility, the code of \myalg is publicly available\footnote{\url{https://github.com/SaulUrso/CoMask}}.

\subsection{Dataset}

We consider three widely used benchmark datasets: \textbf{\cif{}}~\cite{krizhevsky2009learning}, \textbf{\fem{}}~\cite{caldasLEAF2019}, and \textbf{\har{}}~\cite{ouyang2021clusterfl}. 
Data are partitioned using dataset-specific strategies. For \cif{}, we distribute data across $100$ clients using a Dirichlet distribution with $\alpha=0.5$ and $\alpha=0.1$ to model increasing non-IIDness. For \har{}, we use $120$ users, while for \fem{} we randomly select $3000$ of the $3597$ available clients.
Table~\ref{tab:datasets} summarizes the datasets and reports the Hopkins statistic~\cite{HaigStatistical1996}, which measures clusterability, and the average pairwise Hellinger distance (HD)~\cite{gutierrezFedArtML2024}, which measures statistical heterogeneity. Higher Hopkins values indicate stronger cluster tendency, while higher HD values indicate more heterogeneous client distributions.
The datasets cover different regimes: \har{} shows the strongest clusterability and lowest heterogeneity, \fem{} represents an intermediate case, and \cif{} provides the most challenging clustering setting, with lower clusterability and higher heterogeneity. This allows us to assess \myalg{} across progressively harder non-IID scenarios.

\subsection{Learning models}
To evaluate the performance of \myalg{}, we compare it against various established methods: \fed, which serves as the standard federated learning baseline; \scaf, a foundational approach for addressing client drift in non-IID scenarios; \her, which provides a robust comparison for personalized pruning strategies; \pac{}, which clusters clients based on data similarity using dataset embeddings; 
all previously mentioned in Sec. \ref{sec:related-work}.

\subsection{Hyperparameter Settings}

We use grid search to select hyperparameters for all datasets and methods. Each experiment runs for $500$ communication rounds, sampling $10$ clients per round for \har{} and \cif{}, and $30$ for \fem{}~\cite{mcmahanFedAvg,caldasLEAF2019}. \myalg{} preserves the same total participation rate, sampling clients from each cluster proportionally to its size.
Selected clients train locally for $5$ epochs using SGD with full-batch updates. For \myalg{} and \her{}, $10\%$ of each client's training data is reserved for validation.
Unless otherwise stated, \myalg{} uses a $30\%$ pruning rate over three mask-consolidation steps. We evaluate 2, 4, and 8 clusters for \har{} and \cif{}, and 4, 8, and 16 for \fem{}, reflecting the larger number of exemplars identified for \fem{} by Affinity Propagation.eater size, as Affinity Propagation identified more representative exemplars for this dataset.

\subsection{Evaluation Metrics}

\noindent \textbf{Global Test Accuracy}: Accuracy of each cluster model on the test data of clients in that cluster, averaged across clients and weighted by their local dataset size~\cite{vahidian2023efficient,chai2024Survey}.

\noindent \textbf{Local Test Accuracy}: Accuracy of each client’s locally fine-tuned model on its own test set. The local model is updated whenever the client participates in an FL round.

\noindent \textbf{Communication Cost}: Total transmitted data, measured in bits. Model parameters are assumed to use 32-bit floating-point precision, while pruning masks require one bit per filter.

\noindent \textbf{Accuracy--Communication Ratio}: Global Test Accuracy divided by communication cost, capturing the trade-off between predictive performance and communication efficiency.

Unless otherwise stated, communication cost includes recurrent model exchanges and mask consolidation during training. One-shot costs for embedding exchange, clustering, and leader election are excluded, as they involve compact metadata and are amortized over training.

\section{Experimental results}
\label{sec:results}


\begin{table*}[htbp]
\centering
\begingroup
\footnotesize 
\setlength{\tabcolsep}{4pt} 
\caption{Accuracy (\%) and total communication cost (GB) over 500 rounds. 
Accuracy pairs represent Local (personalized) / Global accuracy. Comm. represents communication cost in GB.}
\label{tab:combined}

\begin{tabular}{lllcccccc}
\toprule
  &  \multicolumn{2}{c}{HarBox} & \multicolumn{2}{c}{FEMNIST} & \multicolumn{2}{c}{CIFAR10-dir0.5} & \multicolumn{2}{c}{CIFAR10-dir0.1} \\
\cmidrule(lr){2-3} \cmidrule(lr){4-5} \cmidrule(lr){6-7} \cmidrule(lr){8-9}
Method  & Acc. &Comm. & Acc. & Comm. & Acc. & Comm. & Acc. & Comm. \\
\midrule
    FedAvg  & \textbf{92.4} / 73.4 &0.57 & \textbf{82.8} / 82.7 & 368.6 & 69.8 / 50.8 & 416.6 & \textbf{89.5} / 35.2 & 416.6 \\
SCAFFOLD  & 71.2 / 72.6 &1.14 & 73.1 / 75.7 & 737.1 & 51.6 / 50.3 & 834.9 & 34.5 / 37.6 & 833.2 \\
    Hermes  & 92.2 / 70.5 &0.45 & 78.7 / 81.8 & 362.8 & 32.9 / 22.6 & \textbf{351.7} & 46.3 / 23.3 & 397.1 \\
PACFL  & 90.0 / 73.5 $\pm$ 10.3 &0.57 & 69.5 / 81.9 & 368.6 & \textbf{71.3} / \textbf{50.9} $\pm$ 1.2 & 416.6 & 87.9 / 32.3 $\pm$ 33.8 & 416.6 \\
CoMask  & 90.5 / \textbf{77.3} $\pm$ 10.3 &\textbf{0.36} & 79.6 / 81.8 $\pm$ 0.8 & \textbf{242.9} & 66.5 / 49.7 $\pm$ 2.0 & 358.4 & 80.3 / \textbf{51.5} $\pm$ 23.0 & \textbf{134.2} \\
\bottomrule
\end{tabular}
\endgroup
\end{table*}

Table~\ref{tab:combined} summarizes accuracy and communication cost over 500 rounds. Overall, \myalg{} offers a favorable accuracy--communication trade-off, with gains varying across datasets.
On \har{}, \myalg{} achieves the highest global accuracy ($77.3\%$) and the lowest communication cost, reducing traffic from $0.57$ GB to $0.36$ GB versus \fed{}. This result is consistent with the high clusterability of \har{} and suggests that a cluster-level mask can capture useful shared structure among clients.
On \fem{}, it reaches global accuracy comparable to PACFL and Hermes and close to \fed{}, while reducing communication by about $34\%$ relative to \fed{}.
On \cif{}-dir0.5, \myalg{} remains close to the dense baselines in global accuracy while reducing communication versus \fed{}, SCAFFOLD, and PACFL. Hermes communicates slightly less, but its global accuracy is less than half that of \myalg{}.
The largest gains appear on \cif{}-dir0.1, where \myalg{} achieves both the highest global accuracy and the lowest communication cost, with about $68\%$ less communication than \fed{}. In this setting, \myalg{} personalized accuracy is lower than \fed{} and PACFL, indicating that the main benefit lies in improving the shared cluster-level model rather than maximizing per-client performance.

\subsection{Vote percentage analysis}

\begin{figure*}[thb]
    \centering
    \includegraphics[width=0.95\linewidth]{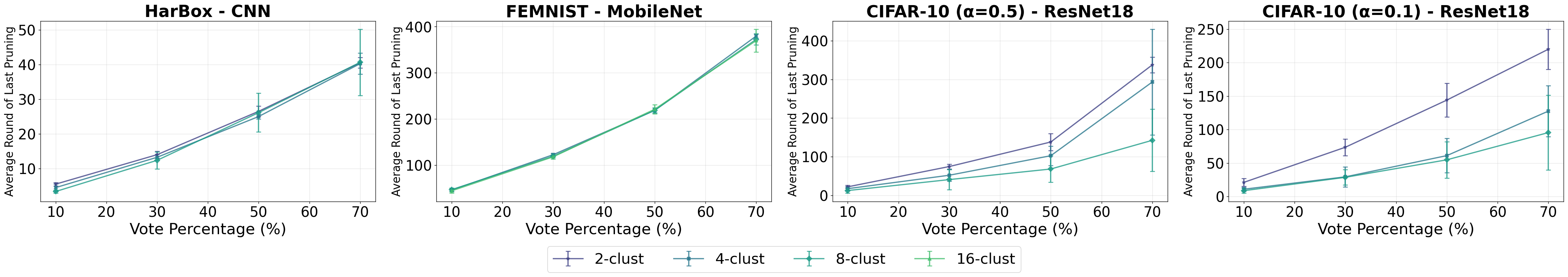}
    \caption{Mean FL rounds required for completing mask consolidation $3$ times across all clusters, evaluated over varying voting percentages. Error bars signify the standard deviation across clusters.}
    \label{fig:vote-rounds}
\end{figure*}

\begin{figure*}[thb]
    \centering
    \includegraphics[width=0.95\linewidth]{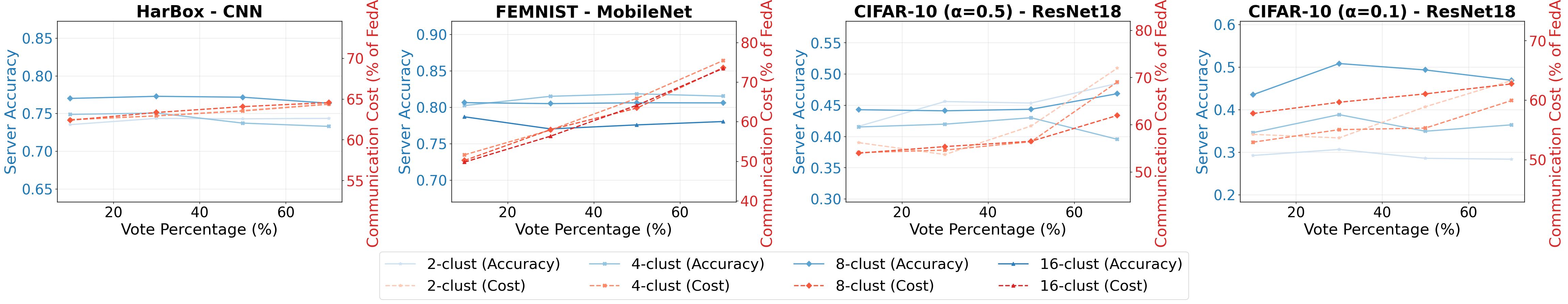}
    \caption{Global test accuracy and communication cost, over ranging voting percentages, by dataset and cluster configuration.}
    \label{fig:acc-cost-cons}
\end{figure*}

\begin{figure*}[thb]
    \centering
    \includegraphics[width=0.95\linewidth]{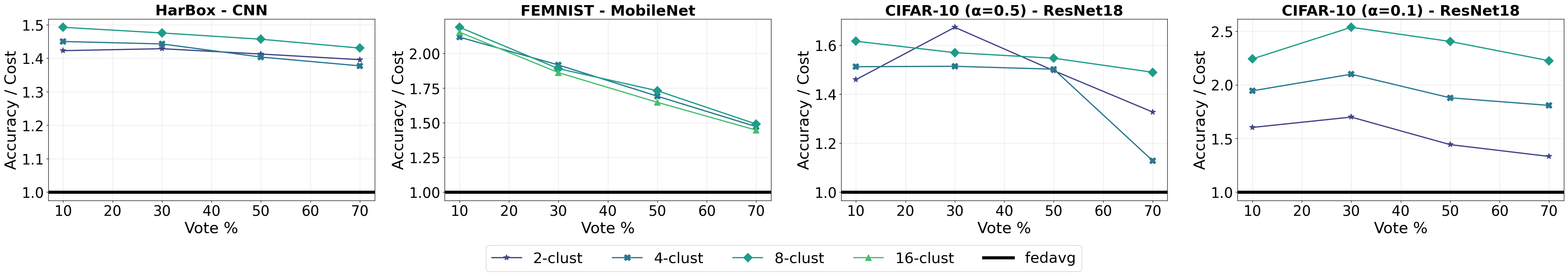}
    \caption{Accuracy-Communication cost ratio,  for different voting percentages, by dataset and cluster configuration (\textbf{higher is better}). All the values are divided by the Accuracy-Communication ratio of \fed.}
    \label{fig:vote-ratio}
\end{figure*}

The quorum size required to compute a cluster-level pruning mask can affect the behavior of \myalg{} along multiple dimensions. On the one hand, increasing the number of required votes may delay the adoption of the final pruning mask. On the other hand, it may influence both accuracy and communication overhead. We analyze these effects in the following experiments. Throughout this analysis, the total pruning rate is fixed to $30\%$.
\figurename{}~\ref{fig:vote-rounds} reports the average number of communication rounds required to reach mask consolidation. As expected, the number of rounds increases proportionally with the required voting percentage. Moreover, consolidation occurs faster on more clusterable and IID scenarios, with \har{} requiring as few as $50$ rounds. While for \har and \fem there is no statistical difference in the number of rounds across the different amounts of clusters,  for \cif we typically observe that having more clusters results in faster pruning: for \cif{}-dir0.1 the $2$-clusters version takes significantly more rounds for obtaining the final pruned model.



\figurename{}~\ref{fig:acc-cost-cons} illustrates the impact of the voting percentage on both Global Test Accuracy and Communication Cost. Accuracy is generally stable across different quorum sizes, especially on HARBox and FEMNIST, indicating that even a relatively small fraction of client votes is sufficient to derive a representative pruning mask. This observation suggests that larger voting pools provide limited accuracy benefits in the evaluated settings. Consequently, reducing the voting percentage directly translates into lower communication overhead without compromising model performance.

This trade-off is further quantified in \figurename{}~\ref{fig:vote-ratio}, which shows the ratio of accuracy to communication cost. In the figure, the Accuracy/Communication cost ratio of \fed{} is used as a baseline, and all other values are expressed relative to it. Across all datasets and clustering configurations, \myalg{} consistently outperforms \fed{}. As expected, the highest gains are achieved with the lower voting percentages (10\% for \har and \fem, 30\% for \cif) yielding improvements ranging from approximately $1.4\times$ up to $2\times$ over the baseline.

\subsection{Pruning ratio analysis}

\begin{figure*}
    \centering
    \includegraphics[width=0.95\linewidth]{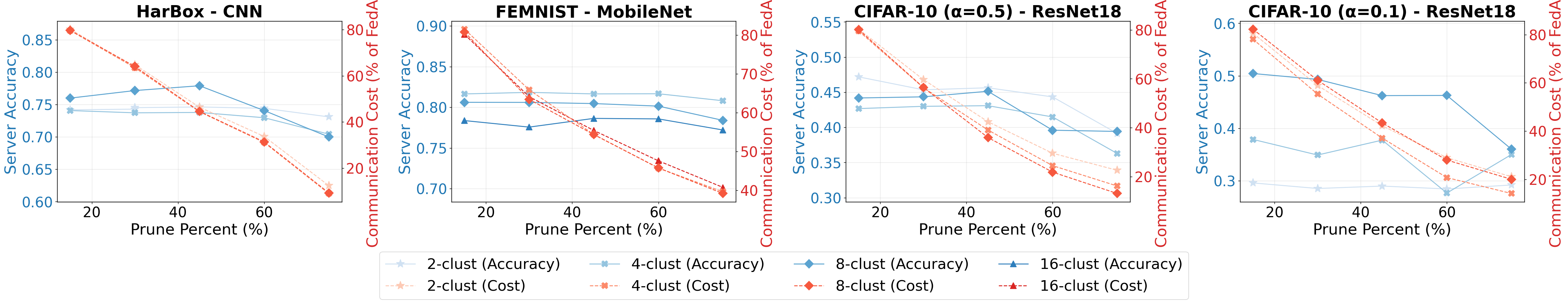}
    \caption{Global test accuracy and communication cost, over ranging pruning percentages, by dataset and cluster configuration.}
    \label{fig:acc-cost-prune}
\end{figure*}

\begin{figure*}
    \centering
    \includegraphics[width=0.95\linewidth]{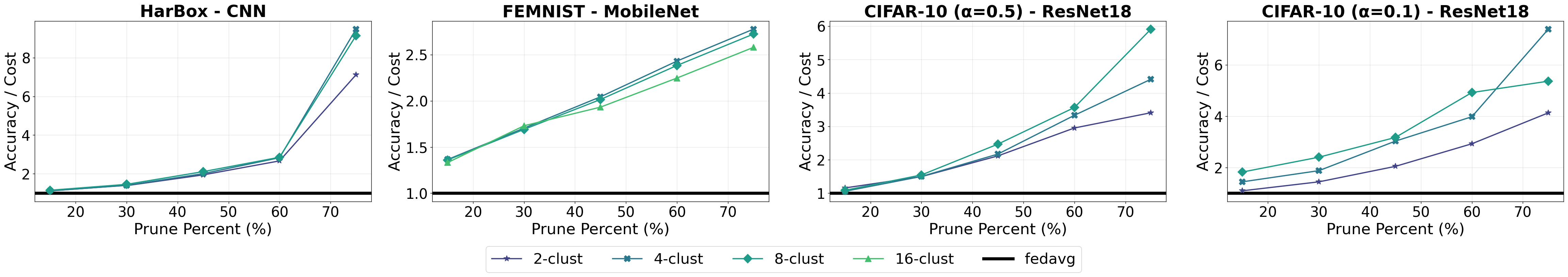}
    \caption{Accuracy-Communication cost ratio,  for different pruning percentages, by dataset and cluster configuration (\textbf{higher is better}). All the values are divided by the Accuracy-Communication ratio of \fed.}
    \label{fig:prune-ratio}
\end{figure*}

Another key parameter of \myalg{} is the pruning ratio induced by the client- and cluster-level masks. Increasing the pruning ratio may negatively affect model accuracy, whereas lower pruning ratios generally result in higher communication overhead. To study this trade-off, \figurename{}~\ref{fig:acc-cost-prune} reports both Global Test Accuracy and Communication Cost as functions of the pruning ratio. Throughout these experiments, the voting percentage is fixed at $50\%$.
The behavior of \myalg{} is consistent across \har{} and \fem{}. In both cases, increasing the pruning ratio has a limited impact on accuracy, resulting at most in a gradual degradation across all cluster configurations. In contrast, both configurations of \cif{} exhibit a sharp drop in accuracy for pruning ratios exceeding $60\%$ in the dir0.5 scenario, whereas in dir0.1 the $2$-clusters configuration behaves similarly, while the $4$- and $8$-clusters configurations exhibit higher sensitivity to pruning and larger accuracy degradation. We attribute this behavior not only to data characteristics, but also to model sensitivity: the ResNet-18 model employed for \cif{} appears more vulnerable to aggressive pruning. From the communication perspective, all datasets and configurations show a substantial reduction in transmitted data as the pruning ratio increases. Compared to \fed{}, communication costs decrease by approximately $20\%$ at low pruning ratios to up to $90\%$ at the highest pruning levels.
These results highlight an inherent trade-off between accuracy preservation and communication efficiency. This trade-off is further examined in \figurename{}~\ref{fig:prune-ratio}, which reports the Accuracy/Communication cost ratio normalized to \fed{}. Across all datasets and clustering configurations, \myalg{} consistently outperforms the baseline. Moreover, the ratio increases with the pruning percentage, indicating that communication savings grow faster than any corresponding loss in accuracy. These findings provide practical guidance for selecting pruning parameters based on system requirements. 
Notably, a pruning ratio of 45\% often provides a favorable compromise, with limited accuracy degradation in most settings while achieving gains between $2\times$ and $3\times$ over the baseline in terms of the Accuracy/Communication cost ratio.
We therefore interpret CoMask primarily as a communication-efficient cluster-level personalization mechanism, rather than as a method that always maximizes absolute accuracy.

\section{Conclusion and Future Works}

\myalg{} is a decentralized federated learning framework that jointly addresses data heterogeneity and communication overhead by combining client clustering with collaborative, cluster-level pruning.
The results show that cluster-level personalization provides an effective compromise between global and fully personalized models. Collaborative mask consolidation substantially reduces communication while preserving competitive accuracy: in the default configuration, \myalg{} reduces communication by approximately 14--68\% compared with FedAvg. Moreover, only a limited number of mask votes and relatively low voting quorums are sufficient to obtain favorable accuracy--communication trade-offs. The approach is expected to provide the largest benefits when client data exhibits meaningful semantic cluster structure.
Overall, these results suggest that structure-aware, cluster-level compression is a promising direction for scalable decentralized federated learning under non-IID data. Future work will focus on dynamic settings with evolving clusters and client participation, validation on physical edge devices, adaptive quorum selection, alternative clustering and leader-election strategies, and predictive communication-cost models.

\bibliographystyle{IEEEtran}
\bibliography{bibliography} 

\end{document}